\documentclass[11pt]{article} 
\usepackage[utf8]{inputenc} 
\usepackage[T1]{fontenc}
\usepackage{lmodern}
\usepackage[letterpaper, margin=1in]{geometry}
\usepackage{graphicx} 
\usepackage{amsmath, amssymb} 
\usepackage{booktabs}        
\usepackage{cite}            
\usepackage{url}             
\usepackage{microtype}       
\usepackage{multirow}
\usepackage{float}
\usepackage{subcaption}
\usepackage{authblk}
\usepackage[colorlinks=true, allcolors=blue]{hyperref}
\usepackage{cleveref}
\usepackage{algorithm}
\usepackage{algpseudocode}

\providecommand{\keywords}[1]{\textbf{Keywords:} #1}

\title{Observation-Guided Test-Time Refinement in Singularity Space}
\author[1]{Eli Bar-Yosef \thanks{Corresponding author: \texttt{elibaryosef@mail.tau.ac.il}}}
\affil[1]{Department of Applied Mathematics, Tel Aviv University, Israel}
\author[1]{Eli Turkel \thanks{Email: \texttt{turkel@tauex.tau.ac.il}}}
\author[2]{Amir Averbuch \thanks{Email: \texttt{amir@math.tau.ac.il}}}
\affil[2]{School of Computer Science and AI, Tel Aviv University, Israel}

\date{}

\numberwithin{equation}{section}
\numberwithin{figure}{section}
\numberwithin{table}{section}

\begin{document}

\maketitle
\begin{abstract}
Representation choice plays a crucial role in learning-based systems, from training to prediction. Yet more attention is given to the model's architecture than to the representation of its predictions. Deep learning-based systems often generate predictions that are difficult for humans to interpret and correct without retraining or introducing additional learned modules. In this work, we ask two questions: Can a prediction be refined at test time using only the available observation? And does a degraded observation, known only at test time, hold enough information to reliably support the refinement? We study these questions through the inverse reconstruction problem for viscous Burgers shocks, introduced in Singularity Space~\cite{baryosef2026singularityspace}. Singularity Space is a generative framework that represents signals through a compact set of complex-plane singularities. An adaptive coarse-to-fine test-time refinement algorithm is applied to the predicted singularity set in a refinement subspace, indirectly correcting localization and scale errors, without modifying the model. We identify this subspace by applying singular value decomposition to the training singularity sets, without access to the underlying partial differential equation or its parameterization and, through coordinate perturbation, determine how strongly observations guide the refinement. We demonstrate this with 64 observations under $10\%$ noise unseen during training. After refinement, the mean reconstruction error ($L_2$) is reduced by $8.7\times$, an improvement of $1.6\times$ over the Fourier Neural Operator baseline. In the zero-shot setting with 8 observations, the mean error is reduced by $2\times$. This demonstrates the potential of models with interpretable structured representations to improve reconstruction performance at test time, even under degraded observations unseen during training.
\end{abstract}


\section{Introduction}
Representation choice in deep learning systems usually describes what the model can learn~\cite{bengio2014representation}. 
Here, we focus on how the representation can be modified, augmented, or corrected after inference. 
In deep-learning-based systems, model predictions are often generated through latent representations that are typically opaque and are not directly human-interpretable~\cite{Schwalbe_2023}. 
This can limit the flexibility of learned systems by making their outputs difficult to interpret, modify, or adapt to dynamic conditions, such as sensor density, placement settings, and noise level.
This inflexibility is typically addressed by model adaptation or through additional learned modules~\cite{xiao2024modeladaptationtesttime}. Other approaches, known as post-hoc explanation methods, offer a way to address the interpretability challenge of black-box predictions. However, they are not faithful to what the original model computes and may be misleading~\cite{rudin2019stop}.
In contrast, learned systems with interpretable representations offer multiple opportunities; one is explicit control over the model's predictions without adding learning complexity that demands higher computational costs. This is often referred to as interpretability-by-design~\cite{barez2026understandingaiinsidestate, rudin2019stop}, where predictions become more accessible for analysis and intervention through a carefully designed architecture or representation.

We examine this opportunity through the Singularity Space~\cite{baryosef2026singularityspace}, a generative framework for signal representation.
The Singularity Space representation models signals through their complex-plane singularities, applied through an inverse reconstruction problem. 
The model is guided by a degraded per-instance observation and predicts a set of mathematical objects - a singularity set that represents the reconstructed signal.
Through an analytic decoder, the prediction is rendered at various resolutions and requires no further learning.
Previous work by Bar-Yosef et al.~\cite{baryosef2026singularityspace} showed that, in zero-shot and unseen noisy shock observations, the predicted reconstructed signal has localization errors that affect the pointwise reconstruction metrics, $L_2$ and $L_\infty$, while preserving the reconstructed signal structure. That work also suggested that test-time optimization could be a promising direction to address these issues. Here, we leverage the representation and its analytical decoder by adding an observation-guided test-time refinement module to the architecture.
The refinement module receives the model's output along with the degraded observation and attempts to correct the per-instance localization and scale errors.

The Singularity Space has two key properties that make such observation-guided test-time optimization especially useful.
First, it predicts compact and interpretable coordinates that correspond to controllable physical changes, such as localization and scale of the reconstructed signal.
Second, the analytic decoder enables us to evaluate different per-instance configurations at relatively low computational cost that scales linearly with the number of singularities.
The objective of this work is not to replace the generative inference process, but rather to complement it with an instance-specific correction stage.

Test-time computation is part of a broader shift toward allocating computation at inference, where ground truth is unavailable, rather than increasing model size or training cost~\cite{xiao2024modeladaptationtesttime, snell2025scaling}. Various test-time approaches are used during the inference process; each modifies different parts of the pipeline. For example, test-time training (TTT) allocates compute for the adaptation of the model's weights~\cite{pmlr-v119-sun20b}. Test-time scaling allocates computation to the sampling process or to steering the generative trajectory~\cite{zhang2025inferencetimescalingdiffmodels}. Others, such as test-time refinement (TTR), typically improve an initial prediction without modifying the base model~\cite{jeon2025iterative, Leung_2022_CVPR}. Our approach follows a TTR-based approach, where the computation is applied directly to the prediction - in our case, the predicted singularity set. This makes it possible to integrate information into the final prediction without modifying the base model, for example when information is private, instance-specific, evolving, or unavailable during training. Here, we use this test-time allocated computation to improve the reconstruction performance.

In this work, we show that an interpretable structured representation, as demonstrated by Singularity Space, can extend a model's capabilities beyond learning and inference.
We show that such a representation allows prediction errors to be corrected through an observation-guided refiner, where the guiding observation can be in- and out-of-distribution.
The availability of an observation does not ensure that the prediction errors are identifiable or reside in a tractable low-dimensional subspace. Therefore, to determine the correction space without relying on prior knowledge of the problem, we analyze the training singularity set using singular value decomposition (SVD)~\cite{Golub1970SingularVD}. Through identifiability-inspired analysis, we evaluate whether the degraded observations hold information to support the refinement process.

\subsubsection*{Our main contributions are:}
\begin{itemize}
     \item \textbf{Test-time refinement of structured predictions:} We demonstrate through the Singularity Space that interpretable structured representation-based predictions can be corrected after inference by applying transformations to the predicted singularities, while keeping the underlying model frozen. We implement this through an adaptive coarse-to-fine search algorithm guided by a per-instance observation, along with an adaptive search range.
     \item \textbf{Refinement subspace and observation sensitivity:} SVD is applied to the training singularity configurations to identify the dominant directions of variation, without using the underlying Burgers partial differential equation (PDE) or its parameterization. These data-driven directions are combined with the adaptive refinement algorithm and a practical identifiability-inspired analysis is used to evaluate the extent to which an observation can support the refinement process. 
     \item \textbf{Reconstruction improvements under out-of-distribution (OOD) degradations:} We show a substantial improvement in reconstruction without retraining, including under OOD observations. With $M=64$ observations, under unseen $5\%$ noise, $L_2$ reconstruction error is reduced from $0.4066$ to $0.0452$ ($\approx 9\times$) post-refinement. 
     Under $10\%$ unseen noise, $L_2$ reconstruction error decreases from $0.5823$ to $0.0668$ after refinement ($\approx 8.7\times$), a $1.6\times$ improvement over the Fourier Neural Operator baseline. In the zero-shot setting, with $M=8$, $L_2$ reconstruction error decreases from $0.0850$ to $0.0415$ post-refinement ($\approx 2\times$).
\end{itemize}

\section{Background}
\label{sec:background}
The Singularity Space~\cite{baryosef2026singularityspace} is a generative diffusion model framework that utilizes meromorphic pole-residue representation. 
This framework is particularly designed for signals with sharp transients that are difficult to represent efficiently through grid-based structure or spectral representations.
Instead of learning a distribution over fixed amplitudes, the Singularity Space framework learns the distribution over pole-residue representation of signals through a diffusion transformer-based model. 
Given $N$ singularities representing the physical signal $u$, its singularity set configuration is denoted by 
\begin{equation}
V=\{(z_k,r_k)\}_{k=1}^{N}, 
\label{eq:formal_singularity_set}
\end{equation}
where $z_k=x_k+iy_k\in\mathbb{C}$ is the $k$-th pole with $r_k \in \mathbb{C}$ as its corresponding residue.
The Singularity Space model represents the $K=N/2$ singularities of the upper-half-plane (excluding conjugate pairs) by:
\begin{equation}
\mathcal Q=\{q_k\}_{k=1}^{K}, 
\label{eq:singularity_set}
\end{equation}
where $q_k= [\Re(z_k),\log(\Im(z_k)),\Re(r_k),\Im(r_k)]^\top\in\mathbb{R}^4$.

The Singularity Space model learns these configurations through a conditional diffusion model combined with a transformer backbone designed specifically for singularity sets. The model predicts a singularity configuration $\hat{\mathcal{Q}}_0 \in \mathbb{R}^{4K}$, conditioned on unseen, noisy and sparse observation $c_M=\{c(x_i)\}_{i=1}^{M}$, where $M$ denotes the number of samples. Through a non-learned analytical decoder denoted by $\mathcal D$, the complex representation is mapped to the physical domain: 
\begin{equation}
\hat u(x)=\mathcal D(\hat{\mathcal Q}_0) =\sum_{k=1}^{K}\left(\frac{\hat r_k}{x-\hat z_k}+\frac{\hat r_k^*}{x-\hat z_k^*}\right)
\label{eq:singularity_decoder}
\end{equation}
where $K$ is the number of upper half-plane predicted singularities. Together with their complex conjugates they result in the $N$ singularity set, used to reconstruct the physical signal.
The Singularity Space prediction $\hat{\mathcal{Q}}_0$ is a compact and interpretable representation of the reconstructed signal. Changes in the singularity set affect the signal structure. Thus, this representation allows a direct exposure of the structural properties of the signal and can be analyzed and modified efficiently. 
Our current work is motivated by Singularity Space representation. This representation makes it possible to operate directly on these predictions after inference to improve the prediction precision without using additional learned modules or modifying the base model.  

\section{Related Work}
This work mainly lies at the intersection of multiple research disciplines, from identifiability analysis~\cite{raue2009identifiability,wieland2021} that studies whether unknown quantities can be determined from observations to the allocation of test-time computation~\cite{xiao2024modeladaptationtesttime, welleck2024from} for improving models and their predictions.

Test-time methods have recently attracted increasing attention as models become larger and more diverse. These methods are often used to improve generalization by allocating compute post-training. There are several different classes of test-time approaches~\cite{xiao2024modeladaptationtesttime}. Some improve the model's internal state, parameters or distribution by using test instances~\cite{pmlr-v119-sun20b}, an approach typically known as test-time training. Others perform test-time scaling by allocating additional computation during generation for reasoning or generative sampling~\cite{snell2025scaling,zhang2025inferencetimescalingdiffmodels}, while keeping the model's internal state fixed. 
A relevant post-inference approach, often referred to as test-time refinement (TTR), is presented by Leung et al.~\cite{Leung_2022_CVPR}. In this approach, a refinement process is applied to the output of a black-box reconstruction neural network by training an additional, smaller neural network. Another approach, presented by Vella et al.~\cite{vella2021M} in medical images, reuses an observation to enforce measurement consistency on the high-dimensional full signal. In contrast, we perform an adaptive test-time search over a discovered low-dimensional refinement subspace and refine the predicted singularities, without retraining or introducing learned models.

To effectively reuse the given observation, our work uses identifiability-inspired analysis. Identifiability is a concept that is often used in inverse problems to determine whether an unknown quantity in an observation can be determined, both in ideal and non-ideal conditions, such as in cases of noise and partial observations. 
These ideas are referred to as structural and practical identifiability~\cite{raue2009identifiability, wieland2021}. A common approach in identifiability analysis is to use Fisher information and local sensitivity approximations~\cite{wieland2021}. Instead, our work uses a profile-likelihood-inspired analysis~\cite{raue2009identifiability}. We use test-time analysis to determine the unknown parameters, such as the amount of localization shift and the scale factor. This is done by perturbing the Singularity Space coordinates and inspecting the loss landscape over a refinement range. Flat regions indicate that the quantity is poorly identifiable, while a sharply constrained region indicates that it can be more easily determined by the available observations.

\section{Methodology}
Adaptive refinement process operates directly on the predicted singularity set $\hat{\mathcal{Q}}_0$ as defined in Eq.~\ref{eq:singularity_set}. Each singularity has a physical meaning; together, the singularity set represents a reconstructed signal.
Our goal is: given a predicted singularity set $\hat{\mathcal{Q}}_{0}$ and an observation $c_M$, we wish to correct $\hat{\mathcal{Q}}_{0}$ by refining its singularities through various transformations.

\begin{figure}[!ht]
    \centering
    \includegraphics[page=1,width=0.5\linewidth]{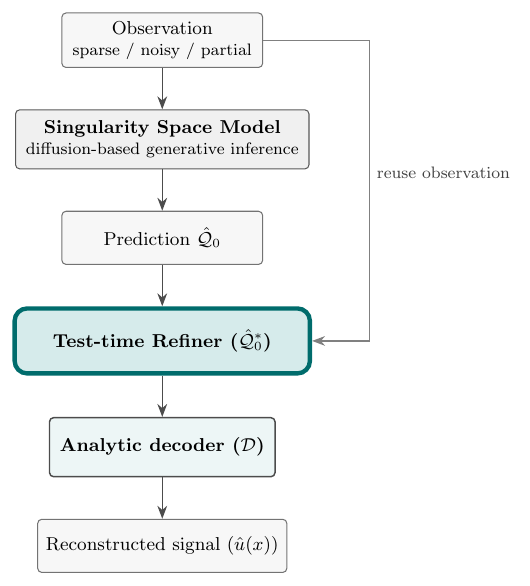}
    \caption{Inference pipeline of the Singularity Space architecture with the prediction's refinement. A degraded observation guides the diffusion-based model from pure noise into a valid singularity configuration ($\hat{\mathcal{Q}}_{0}$). The predicted configuration is then refined at test-time using the same instance-specific observation, producing $\hat{\mathcal{Q}}_{0}^{*}$. Finally, the analytic decoder $\mathcal{D}$ defined in Eq.~\ref{eq:singularity_decoder} reconstructs the final signal $\hat{u}(x)$.}
    \label{fig:singularity_refinement_dig}
\end{figure}

We define the optimal refined singularity set $\hat{\mathcal{Q}}_{0}^{*}$ as follows:
\begin{equation}
    \hat{\mathcal{Q}}_{0}^{*} = T_{\theta^{*}}(\hat{\mathcal{Q}}_0),
\end{equation}
where $T_\theta$ is the refinement transformation and $\theta \in \mathbb{R}^{d}$ determines the $d$ parameters of transformation applied to the singularity set. The optimal candidate is defined as:
\begin{equation}
    \theta^{*} = \arg\min_{\theta \in \Theta}\frac{1}{M}\|\mathcal{D}_M(T_{\theta}(\hat{\mathcal{Q}}_0)) - {c}_M\|_2^2,
    \label{eq:refinement_obj}
\end{equation}
where $\Theta$ is the set of all evaluated candidate values of the refinement parameter $\theta$, sampled by the refinement process (described in Section~\ref{sec:refinement_algo}). $\mathcal{D}_M$ is the analytic decoder defined in Eq.~\ref{eq:singularity_decoder}, evaluated only at the $M$ observation locations. 
As shown in Fig.~\ref{fig:singularity_refinement_dig}, the test-time refiner module is introduced just after the model's final prediction and operates on each output independently. The inputs passed to the refiner module are an observation $c_M$, reused from the inference input and used as an instance-specific correction signal, and its sparse observation setting $M$. These are not part of the ground truth and are assumed to be available in real-world sensing systems. 

\subsection{Discovering a Refinement Subspace}
\label{sec:refine_subspace}
In this work, as defined in Section~\ref{sec:background}, signals are represented by $N$ singularities. For large $N$, refining each individual singularity would require a high-dimensional search. Here, our objective is to find, through a data-driven procedure, without relying on the equation (e.g., Burgers) or its parameters, a smaller subspace in which the singularity sets reside and the reduced refinement variables can be determined. 

For this purpose, we define the matrix $X \in \mathbb{R}^{m\times 4K}$ where $K = N/2$ is the number of upper-half singularities and $m$ is the number of singularity configurations, each denoted by $\mathcal{Q} \in \mathbb{R}^{4K}$. 
We apply SVD to the centered $X_c$ without feature normalization: $$X_c=U\Sigma W^\top,$$ where the $U$ columns are the left singular vectors, $\Sigma$ is a diagonal matrix with singular values $\sigma_i$ in decreasing order, and the columns of $W$ are the right singular vectors that define the directions of variation of the $4K$-dimensional Singularity Space representation. The dominant directions of variation are used to define a reduced refinement subspace, and their significance is given by the corresponding singular values $\sigma_i$. This allows the relevant directions to be discovered without using the PDE or its parameters. This suggests that a similar analysis could be applied to other problems represented in the Singularity Space.

\begin{figure}[!ht]
    \centering
    \includegraphics[page=1,width=0.60\linewidth]{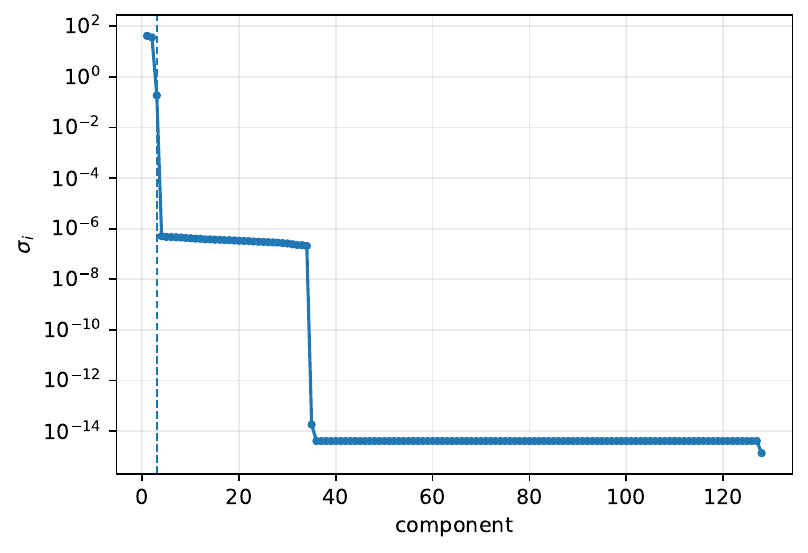}
    \caption{Singular-value spectrum derived by analyzing the $m$ singularity configurations in $X$; We identify the three dominant singular values that can be utilized during the refinement process, without prior knowledge of the Burgers problem.}
    \label{fig:singularity_burgers_svd_analysis}
\end{figure}

\paragraph{Burgers Refinement Subspace.}
As shown in Fig.~\ref{fig:singularity_burgers_svd_analysis}, we apply this analysis to Burgers upper-half singularity sets with $K=32$. There are three dominant singular components, followed by a large drop ($\sigma_3/\sigma_4 \approx 3.6 \times 10^5$) in the singular values. Each directions corresponds to a coordinate of $q_k$: the first component $\sigma_1=41.20$ corresponds to the logarithmic imaginary pole coordinates, the second component $\sigma_2=35.57$ corresponds to the real pole coordinates, and the third component $\sigma_3=0.183$ is associated with the real residue coordinate. Further analysis shows that the coefficients of the associated right singular vectors $W$ are constant across the $32$ singularities, with a relative spread of $\approx 2.9\times10^{-9}$ for the three dominant components. This indicates that the dominant components are aligned with the entire singularity set rather than with each singularity independently. This analysis shows that we can reduce the refinement space further to three collective directions (i.e., two of them associated with localization and scale) instead of $128$.
In this case, using Burgers shocks is an advantage because these three discovered dominant directions can be validated, given the known Burgers analytical solution~\cite{baryosef2026singularityspace}: shock localization, transition width, and residue magnitude. The SVD analysis presented here shows how to identify lower refinement subspace, even when the governing equation or its physical parameters are not supplied. This suggests that the same data-driven analysis could be applied to other singularity set configurations, where the directions of variation are unknown. 

\subsection{Observation Sensitivity and Identifiability}
\label{sec:identifiability}
Reduction of the refinement subspace and the number of refinement variables, as seen in section~\ref{sec:refine_subspace}, is not enough to guarantee that the refinement will be effective. The observation guiding the refinement plays a crucial part in the refinement process, since it might not carry relevant information for correcting the underlying signal. 
Degradation and sparse, noisy observations can affect the identifiability of the refinement parameters. Determining whether unknown parameters can actually be recovered from limited observations is a classical problem in inverse problems~\cite{JACQUEZ1985201,Wang25}. We use identifiability differently from the formal statistical approaches, by evaluating how the reconstruction loss changes under perturbations of a refinement variable. Identifiability is typically separated into structural and practical identifiability~\cite{LAM2022}. 
Here, inspired by practical identifiability, we ask how strongly the observation can support and guide the refinement process by examining the reconstruction loss. 
We analyze how the reconstruction loss of the degraded observation changes under a coordinate perturbation by using the dominant components as described in Section~\ref{sec:refine_subspace}. 

Let $\hat{u}$ denote the reconstructed signal refined through a transformation $T_\theta$:
\begin{equation*}
\hat{u}(\boldsymbol{\theta}) = \mathcal{D_M}(T_{\boldsymbol{\theta}}(\hat{\mathcal{Q}}_0))
\end{equation*}
where $\boldsymbol{\theta}\in\mathbb{R}^{d}$ denotes the parameters of the refinement transformations, $\mathcal{D}_M$ is the analytic decoder evaluated at $M$ observation coordinates. 
We define the generic reconstruction loss as:
\begin{equation}
\label{eq:generic_loss}
L_c(\boldsymbol{\theta}) = \frac{1}{M}\|\hat{\boldsymbol{u}}(\boldsymbol{\theta})-\boldsymbol{c}_M\|_2^2.
\end{equation}

\paragraph{Localization Analysis.}
We begin by analyzing a transformation $T$ that corresponds to the localization error.
Let $\theta = d_x$ denote a group translation, where the predicted singularities are shifted by $d_x$:
$$T_{d_{x}}(\hat{\mathcal{Q}}_0) = \{(x_k + d_x + iy_k, r_k)\}_{k=1}^{K}.$$
The transformation $T$ is evaluated across a fixed interval, $d_x \in [-1,1]$ over $500$ points, such that $d_x \mapsto L_c(d_x)$, where each perturbed singularity configuration is decoded and evaluated against the degraded observation $\boldsymbol{c}_M$ as follows: 
\begin{equation}
\label{eq:localization_loss}
L_c(d_x)=\frac{1}{M}||\hat{\boldsymbol{u}}(d_x)-\boldsymbol{c}_M||^{2}_2 
\end{equation}
where $\boldsymbol{c}_M = \{c(x_i)\}_{i=1}^{M}$ is the degraded observation.

\begin{figure}[H]
    \centering
    \begin{subfigure}[b]{0.35\textwidth}
        \centering
        \includegraphics[width=\textwidth]{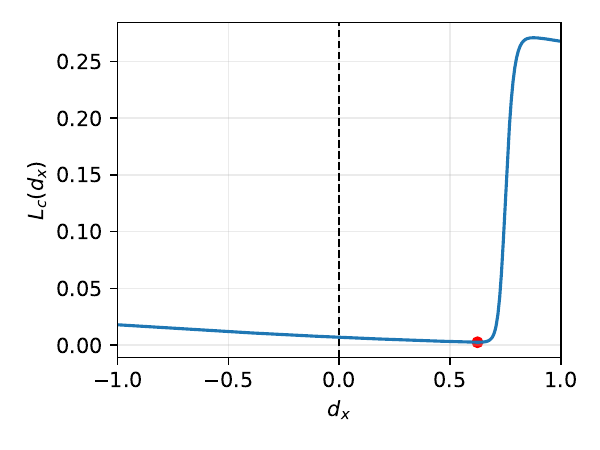}
        \caption{$M=2$}
    \end{subfigure}
    \begin{subfigure}[b]{0.35\textwidth}
        \centering
        \includegraphics[width=\textwidth]{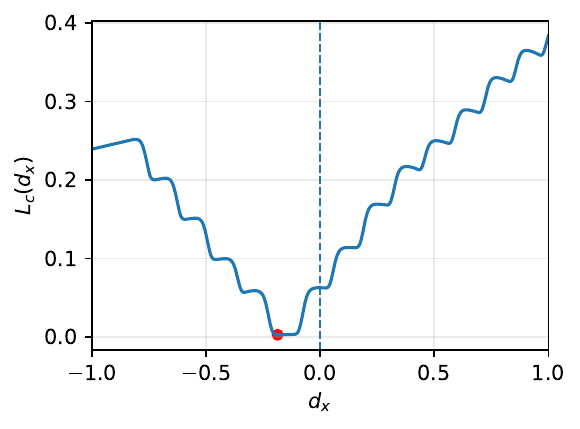}
        \caption{$M=16$}  
    \end{subfigure}
    \begin{subfigure}[b]{0.35\textwidth}
        \centering
        \includegraphics[width=\textwidth]{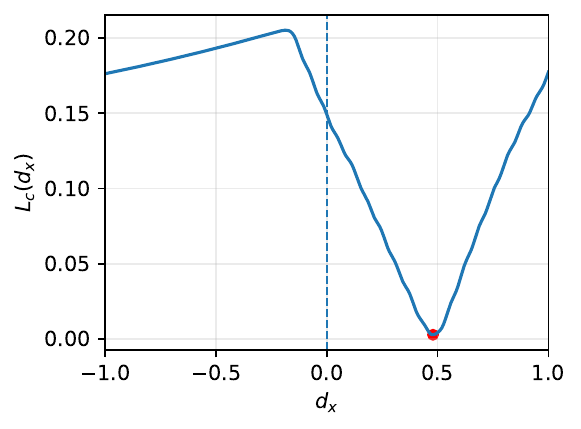}
        \caption{$M=32$}
    \end{subfigure}
    \begin{subfigure}[b]{0.35\textwidth}
        \centering
        \includegraphics[width=\textwidth]{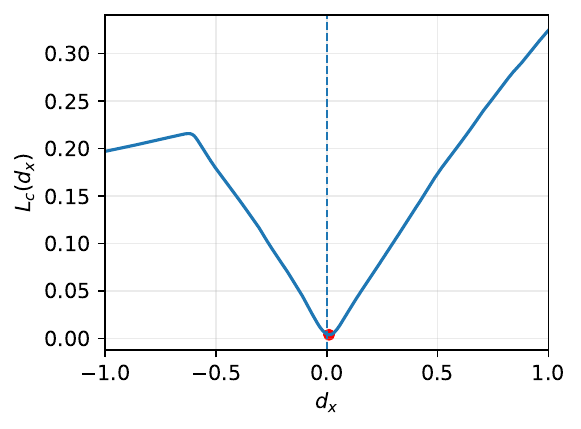}
        \caption{$M=64$}
    \end{subfigure}
    \caption{Reconstruction loss analysis computed as given in Eq.~\ref{eq:localization_loss}. The test-time observation is derived from the same underlying signal under varying sparsity settings: $M=16$, $32$, $64$ and $M=2$. For each setting, the optimal shift $d_x^{*}=\arg\min_{d_x} L_c(d_x)$ is marked in red. In this example, as more information is available, the loss curve shows a narrower and sharper minimum.}
    \label{fig:localization_loss_analysis}
\end{figure}

As shown in Fig.~\ref{fig:localization_loss_analysis}, the localization reconstruction-loss curves change with the information in the observations - the more informative the observation, the sharper the curve. In the low-information setting, $M=2$, the reconstruction loss curve is wider and flat across many shifts. This indicates that the observation has a limited amount of information and perturbations are highly ambiguous in supporting the refinement. This is usually known as weak practical identifiability~\cite{Wang25}.
As the available information in an observation increases, by setting $M=16, 32$ and $64$, the computed curve develops a narrow, sharp minimum. Despite the existence of a sharp minimum, refinement does not necessarily guarantee an improvement in the prediction.

\begin{figure}[!ht]
    \centering
    \includegraphics[page=1,width=0.7\linewidth]{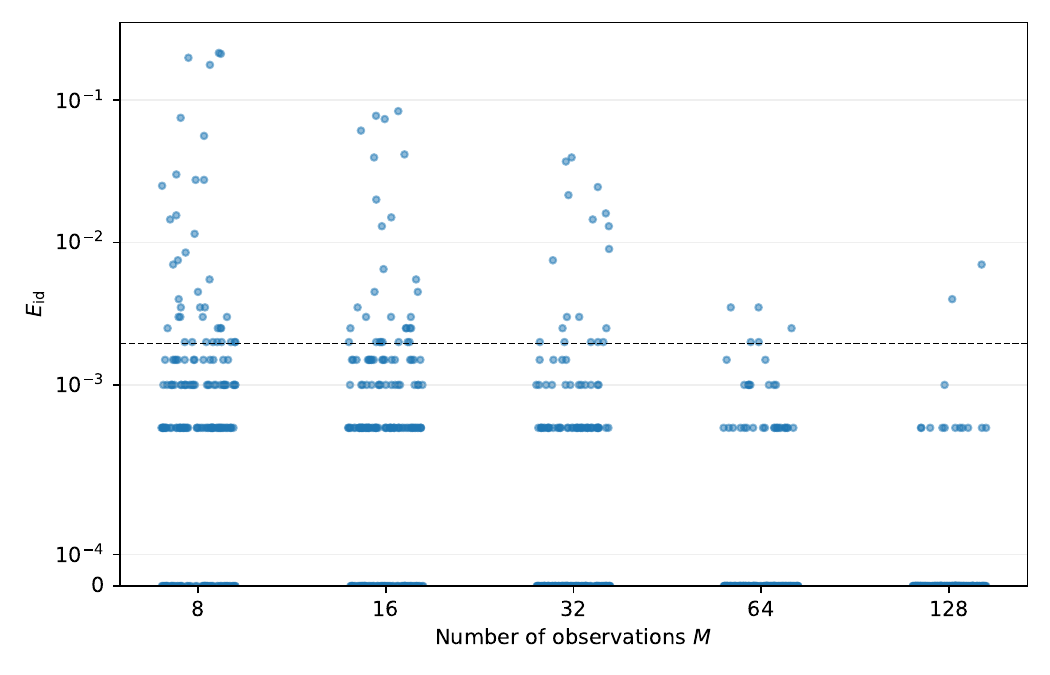}
    \caption{The spread of the distances between the optimal shifts across the test set for $M\in\{8,16,32,64,128\}$. Each point is computed by Eq.~\ref{eq:id_error}. The dashed horizontal line shows where the distance equals a single grid cell (i.e., $E_{\mathrm{id}} = h$).}
    \label{fig:ident_spread_dig}
\end{figure}

These curves are derived from one test instance. To evaluate the reliability across the entire test set, we keep the predictions fixed and use the ground-truth signal as the optimal shift reference. We measure the distance between the optimal shift that fits the observation and the optimal shift that fits the ground-truth signal on the full grid.
We define
\begin{samepage}
\begin{equation}
  E_{\mathrm{id}}=|d_{x,M}^{*}-d_{x,G}^{*}|,
  \label{eq:id_error}
\end{equation}
where $d_{x,M}^{*}$ is the optimal shift that fits a prediction to an observation $c_M$, and $d_{x,G}^{*}$ is the optimal shift that fits the same prediction to a ground-truth signal on the full grid ($G$). 
\end{samepage}
We compute $E_{\mathrm{id}}$ across the test set for $M\in\{8,16,32,64,128\}$. As shown in Fig.~\ref{fig:ident_spread_dig}, as the observation becomes more sparse, the distance between the two optima increases. 
Specifically, $E_{\mathrm{id}}$ exceeds one grid cell in $19.5\%$ of test instances at $M=8$, and $1.0\%$ at $M=128$, where one grid cell is defined as $h = 2/(G-1)$.
However, this does not prove that the observation cannot support the refinement process, but only that the refinement process is less reliable. 

\paragraph{Scale Analysis.}
A similar argument applies to scale. A scale transformation is applied to the predicted singularity set, where $\theta = s_y$:
$$T_{s_{y}}(\hat{\mathcal{Q}}_0)=\{(x_k+i\,s_{y}y_{k},\,r_k)\}_{k=1}^{K}.$$ 
This transformation keeps the real coordinates and residue fixed, while modifying the pole's imaginary part. The physical interpretation depends on the underlying singularity configuration. As an example, the transformation $T_{s_{y}}$ is applied across a fixed interval $s_y \in [0.5, 2.0]$. By perturbing the predicted singularities, we can determine how strongly the information in the observation supports the scale refinement process. In the low-information case ($M=2$), the loss curve is wider, resulting in a weaker practical identifiability for the scale parameter. As the observation density increases, the loss curve becomes more localized around the evaluated scale, indicating a stronger identifiability. Unlike localization, the scale loss curves are wider, showing weaker identifiability for scale. As with localization, even though the refinement curves support practical identifiability, the refinement is not guaranteed to improve the scale. In both cases, the non-convex curves motivate a search strategy that can evaluate multiple regions. For this, we suggest a coarse-to-fine search refinement strategy introduced in Section~\ref{sec:refinement_algo}.

\begin{figure}[H]
\centering
    \begin{subfigure}[b]{0.35\textwidth}
    \centering
        \includegraphics[width=\textwidth]{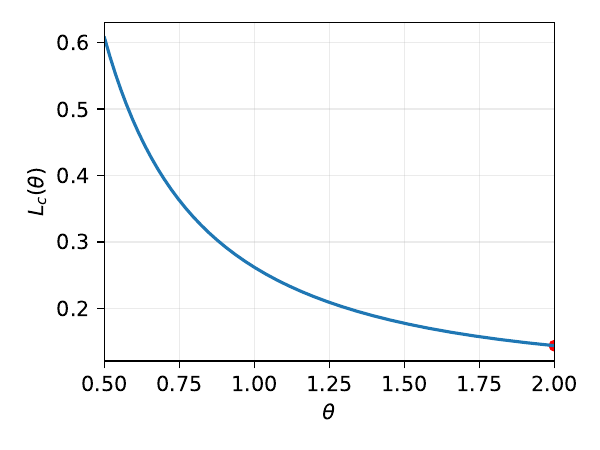}
        \caption{$M=2$}
    \end{subfigure}
    \begin{subfigure}[b]{0.35\textwidth}
        \centering
        \includegraphics[width=\textwidth]{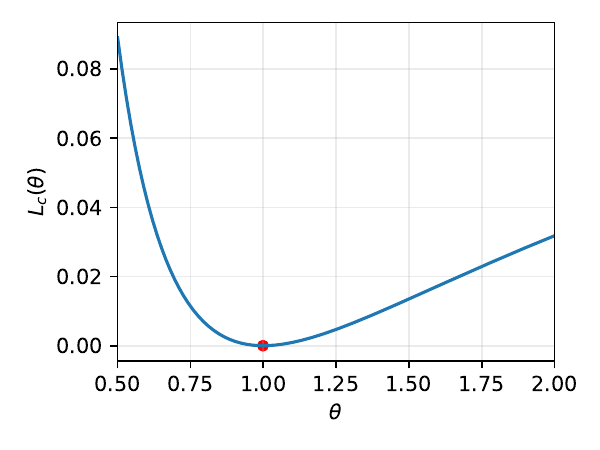}
        \caption{$M=64$}
    \end{subfigure}
    \caption{Scale loss curves for $M=2$ and $M=64$. In this example, for highly sparse $M=2$, the loss curve does not show a well-defined minimum, while for $M=64$, the loss curve shows a more localized minimum around the preferred scale. Both show weaker practical identifiability compared to localization. The optimal scale $s_y^{*}=\arg\min_{s_y} L_c(s_y)$ is marked in red.}
    \label{fig:scale_loss_analysis}
\end{figure}

\subsection{Coarse-to-Fine Test-Time Refinement}
\label{sec:refinement_algo}
The reconstruction loss analysis described in Section~\ref{sec:identifiability} suggests that even in a low-information regime, degraded observations can still hold information that improves the prediction. However, especially in high-sparsity settings, the refinement process is not guaranteed to improve the reconstruction. This motivates us to implement an observation-guided test-time refinement Algorithm~\ref{algo:localization_scale_refinement} to improve the performance of Singularity Space model predictions through adaptive search that explores the refinement space. 

\begin{algorithm}[!ht]
\caption{Observation-Guided Coarse-to-Fine Test-Time Refinement}
\label{algo:localization_scale_refinement}
\begin{algorithmic}[1]
\State \textbf{Input:} 
$\hat{\mathcal{Q}}_0$ - predicted singularity representation; \\
$\mathbf{c}_M$ - guiding observation; \\
$R_0$ - initial radius search; \\
$R_{\max}$ - maximum search radius; \\
$S$ - number of stages; \\
$(n_1,\dots,n_S)$ - number of candidates in each stage; \\ 
$\theta_{id}$ - identity of the refinement operation (e.g. localization: $\theta_{id} = 0$ , scale: $\theta_{id}=1$); 

\State \textbf{Output:} $\hat{\mathcal{Q}}_0^{*}$ - refined singularity representation
\State set $\theta_{\text{best}} = \theta_{id},$ $L_{\text{best}} = \infty$ - holds the current best $\theta$ and loss during the search, respectively
\State set $R = R_{0}$ and $R_{\text{prev}} = 0$
\State let $L_c(\theta)$ be the reconstruction loss defined in Eq.~\ref{eq:generic_loss}

\While{$R \leq R_{\max}$}
    \State set $\theta = \theta_{id}$ and $R_\delta = R$
    \For{$j = 1,\dots,S$}
            \If{$j = 1$ and $R_{\text{prev}} > 0$}
                \State sample $C_j$ over $[\theta -R, \theta -R_{\text{prev}}]\cup[\theta + R_{\text{prev}}, \theta+ R]$
                \State set $R_\delta = \frac{2(R-R_{\text{prev}})}{n_{j}-1}$
            \Else
                \State sample candidates $C_j$ over $[\theta-R_\delta,\,\theta+R_\delta]$
                \State set $R_\delta = \frac{2R_\delta}{n_{j}-1}$
            \EndIf
            \State set $\theta_{j, \text{best}}= \arg\min_{\theta \in C_j}{L_c(\theta)}$
            \State set $\theta = \theta_{j,\text{best}}$
    \EndFor

    \If{$L_c(\theta) < L_{\text{best}}$}
        \State set $\theta_{\text{best}} = \theta$ and $L_{\text{best}} = L_c(\theta)$
    \EndIf

    \State set $R_{\text{prev}} = R$
    \State set $R = 2R$

\EndWhile

\State set $\theta^{*} = \theta_{best}$
\State set $\hat{\mathcal{Q}}_0^{*} = T_{\theta^{*}}(\hat{\mathcal{Q}}_0)$
\State \textbf{Return:} $\hat{\mathcal{Q}}_0^{*}$

\end{algorithmic}
\end{algorithm}
Algorithm~\ref{algo:localization_scale_refinement} performs an adaptive coarse-to-fine refinement by applying a multi-stage search process, guided by a degraded signal observation denoted as $c_M$. The adaptive search starts from an initial search radius $R_0$ and iterates until a given maximum radius $R_{\text{max}}$. Each coarse-to-fine iteration consists of $S$ stages, where the number of candidates at each stage is given by $(n_1, \dots ,n_{S})$. So, at stage $j$, we retrieve $n_j$ perturbation candidates and evaluate each of them through the loss function $L_c$ defined in Eq.~\ref{eq:generic_loss}. The candidates are evaluated through the analytical decoder $D$ with computational complexity of $O(KM)$ per candidate. This cost is not dependent on the reconstruction grid size $G$ but on $M$ observation locations. For each stage $j>1$, the best candidate $\theta^{(j-1)}$ is used as the center of the next stage with a reduced radius given by: $$R_\delta^{(j)}=\frac{2R_\delta^{(j-1)}}{n_{j-1}-1}.$$ The reduction of $R_\delta^{(j)}$ is determined by $n_{j-1}$ of the previous stage, making the search finer across stages. This process is repeated, extending $R$ after every multi-stage refinement, up to the maximum radius $R_{\max}$. The algorithm is optimized to scan the expanding search region by avoiding previously scanned regions, thus, on every new coarse expansion, the previous region is excluded, such that $[\theta_{id}-R, \theta_{id}-R_\text{prev}] \cup [\theta_{id} + R_\text{prev}, \theta_{id} + R]$ is sampled, avoiding repeated sampling of the same region. This algorithm is instantiated with different search parameters for localization and scale refinement, as presented in Section~\ref{sec:experimental_setup}. The refined output can be decoded at different resolutions without running the algorithm again. 

\section{Experimental Results}
The primary objective of the experiments is to evaluate the observation-guided refinement algorithm described in Section~\ref{sec:refinement_algo} when applied to predictions generated by the frozen Singularity Space model. The model was trained on viscous Burgers shocks, where the provided guiding signal is a degraded shock observation under various resolutions. The degradation settings for inference include unseen test-time noise, and zero-shot observation resolutions outside of the training distribution. In the Singularity Space paper~\cite{baryosef2026singularityspace}, the experiments are defined as an inverse reconstruction problem with the goal of recovering the original signal from a degraded observation. 
Here, the objective is to determine how strongly the available information in degraded observations can guide the analytical refinement algorithm and improve the Singularity Space predictions. The test-time refinement is performed without retraining or adding additional learned models. We compare against the Fourier Neural Operator (FNO)~\cite{neuraloperatorFNO} and Adaptive Antoulas-Anderson (AAA)~\cite{Nakatsukasa_2018} baselines, as previously reported in Bar-Yosef et. al.~\cite{baryosef2026singularityspace}. 

\subsection{Experimental Setup} 
\label{sec:experimental_setup}
The Singularity Space model was trained on viscous Burgers shocks. In these experiments, we use the same trained model without any fine-tuning or retraining.
We use the same experiments and training settings as in~\cite{baryosef2026singularityspace} with various resolutions: $M\in\{16,32,64\}$, a grid of size $G=1024$ over the domain $[-1,1]$ and an upper-half truncated representation of $K=32$.
We evaluate the refinement algorithm on a set of $200$ test samples. These test samples are generated with varying observation resolutions $M$ and randomized shock centers, viscosities and amplitudes. Thus, every observation provides different guiding information to the refinement process. Furthermore, in some of these tests we add unseen Gaussian noise at various levels (i.e., $5\%$, $10\%$), scaled relative to the signal RMS, as well as using out-of-distribution sparse observations, unseen by the Singularity Space model during training.
For the localization correction, the search configuration used in these experiments includes three coarse-to-fine stages denoted by $S=3$ with a candidate count of each stage given by the tuple $(31, 21, 21)$, $R_{\text{max}} = 512h$, where $h$ is the grid spacing over the interval $[-1,1]$ defined as $h=\frac{2}{G-1}=\frac{2}{1023}$, and an initial search radius $R_0=h$. 
For the scale correction, the refinement algorithm is configured with $\theta_{id} = 1$, with a maximum search radius $R_0=R_{max} = 0.5$ and a single refinement step $S=1$, with $n_1 = 41$ candidates. This corresponds to a search interval of $s_y\in[0.5,1.5]$ (narrower than the one in Section~\ref{sec:identifiability}).

The analysis in Section~\ref{sec:refine_subspace} discovered three dominant directions. Here, we focus on two directions: localization and scale, where the refinement process already shows a significant improvement. Refinement of the third direction is left for future work. 
Similar to the previous work~\cite{baryosef2026singularityspace}, we evaluate against $L_1$, $L_2$, $L_\infty$, and the TV ratio across all tests. We also report the X-off metric, which denotes the difference between the predicted (or refined) median singularity location and the true location defined in~\cite{baryosef2026singularityspace} as $\mathrm{X\text{-}off}=\mathbb{E}[|\hat{x}_c-x_c|]$, where $\hat{x}_c=\operatorname{median}_k\Re(\hat{z_k})$. Ground truth is used for diagnostics only and is not available to the refinement algorithm.

\subsection{Inverse Reconstruction with Test-Time Noise}
\label{sec:experimental_testtime_noise}
In this experiment, we apply various levels of Gaussian noise to the observation. The model was not trained under these noise conditions. 
As previously reported~\cite{baryosef2026singularityspace}, predictions degraded under these evaluation settings. We evaluate the ability of the refinement algorithm given a degraded observation to improve the generated predictions without retraining or adding additional learned models. 
The evaluation is performed on $200$ test-samples, at $M=64$ under both clean observations and test-time noise levels of $5\%$ and $10\%$. The refinement algorithm is configured for both localization and scale, first localization is applied then its output is used with the scale correction.

\begin{table}[!ht]
\centering
\caption{Noise robustness at $M=64$. These results include the corresponding FNO and AAA metrics. The test-time localization and scale refinement Algorithm~\ref{algo:localization_scale_refinement} is applied to the predictions, showing improvement across most pointwise reconstruction metrics, while preserving its structural properties. Lower values are better for $L_1/L_2/L_{\infty}$; a TV Ratio closer to one is better.}
\label{tab:m64_refinement}
\begin{tabular}{clrrrrr}
\toprule
Noise & Method
& $L_1$
& $L_2$
& $L_\infty$
& TV Ratio
& X-Off (pole) \\
\midrule

0\%
& FNO & \textbf{0.00026} & 0.00056 & 0.00476 & 1.00310 & -- \\
& AAA & 0.00795 & 0.04956 & 0.43571 & 1.15150 & -- \\
& Singularity & 0.00058 & 0.00204 & 0.01600 & \textbf{1.00000} & 0.00021 \\
& + Loc. Refinement & 0.00031 & \textbf{0.00045} &  \textbf{0.00199} & 1.00008 & 0.00007 \\
& + Scale Refinement & 0.00031 & \textbf{0.00045} & \textbf{0.00199} & 1.00008 & 0.00007 \\
\midrule

5\%
& FNO & 0.03640 & 0.06015 & 0.34847 & 1.71100 & -- \\
& AAA & 0.22115 & 4.12978 & 92.82689 & 79.78510 & -- \\
& Singularity & 0.16474 & 0.40657 & 1.66074 &  1.05470 & 0.04200 \\ 
& + Loc. Refinement & 0.06249 & 0.07764 &  0.24633 & 1.05784 & 0.00431 \\
& + Scale Refinement & \textbf{0.03312} & \textbf{0.04519} & \textbf{0.19602} & \textbf{0.98908} &  0.00431 \\
\midrule

10\%
& FNO & 0.07159 & 0.10882 & 0.56011 & 2.65360 & -- \\
& AAA & 0.33626 & 5.32724 & 122.50533 & 109.91340 & -- \\
& Singularity & 0.28874 & 0.58231 & 1.94370 & 1.18390 & 0.06275 \\
& + Loc. Refinement & 0.12263 & 0.14163 & 0.38987 & 1.16531 & 0.01686 \\
& + Scale Refinement & \textbf{0.05073} & \textbf{0.06680} & \textbf{0.29029} & \textbf{0.99494} & 0.01686 \\

\bottomrule
\end{tabular}
\end{table}

Table~\ref{tab:m64_refinement} shows improvements in most of the point-wise reconstruction metrics while keeping the TV ratio close to one, indicating structural preservation of the initial predictions as presented in the previous work~\cite{baryosef2026singularityspace}. More specifically, the test-time localization refinement algorithm reduces the $L_2$ error from $0.00204$ to $0.00045$ under clean observations. Under $5\%$ noise from $0.40657$ to $0.07764$ corresponding to a $5.2\times$ reduction, and from $0.58231$ to $0.14163$ at $10\%$ noise, a $4.1\times$ reduction. Most of these improvements are attributed to localization error correction, as indicated by the X-off metric. 
Further improvement can be observed by applying the scale refinement to the localization-corrected singularities. 
Under $5\%$ noise, the $L_2$ error decreases from $0.07764$ to $0.04519$ and under $10\%$ noise it decreases from $0.14163$ to $0.06680$. In addition, $L_2$ reconstruction error of the per-instance output is inspected to evaluate the consistency of the refinement algorithm. Under $M=64$ setting with $10\%$, we found that the refinement improves the reconstruction error in all the $200$ samples, similar to the mean reconstruction performance. As expected, the X-off metric is unchanged during scale refinement, showing that the transformation corrects the structural scale (i.e., imaginary pole) and leaving other coordinates fixed. 

Under noise, FNO shows lower $L_1$ and $L_2$ errors compared with localization refinement. However, by applying the scale refinement, Singularity Space achieves lower $L_1$, $L_2$, and $L_\infty$ errors than the FNO baseline, while the TV ratio stays close to one. Equally important, without noise, the localization refinement algorithm improves both $L_2$ and $L_\infty$, while the subsequent scale refinement does not affect the localization results. 
These results indicate that subsequent scale refinements can improve performance despite its weaker practical identifiability, as discussed in Section~\ref{sec:identifiability}, showing that a broader minimum can still support signal recovery.   

\subsection{Zero-Shot Sparse Refinement}
\label{sec:experimental_zeroshot}
Singularity Space model was trained on the observations at $M\in\{16,32,64\}$ and then evaluated on $M=8$ and $M=128$, which were unseen during training.
We apply the TTR Algorithm~\ref{algo:localization_scale_refinement} to these zero-shot predictions. Both localization and scale refinement are applied to the predicted singularities. The same observation used to generate the zero-shot prediction is reused by the test-time refinement algorithm to correct the predicted singularities.   

\begin{table}[!htbp]
\centering
\caption{
Zero-shot reconstruction at $M=8$ and $M=128$, both are outside the training set $M\in\{16,32,64\}$. The test-time localization and scale refinement Algorithm~\ref{algo:localization_scale_refinement} is applied to the predictions, showing a substantial improvement in most metrics.}
\label{tab:zeroshot_refinement}
\begin{tabular}{clrrrrr}
\toprule
$M$ & Method
& $L_1$
& $L_2$
& $L_\infty$
& TV Ratio
& X-Off (pole) \\
\midrule

8
& FNO & 0.09800 & 0.36040 & 1.58300 & 1.17000 & -- \\
& Singularity Space & 0.03840 & 0.08500 & 0.36900 & 1.00300 & 0.01750 \\
& + Loc. Refinement & 0.01650 & 0.04183 & 0.19027 & 1.00250 & 0.00612 \\
& + Scale Refinement & \textbf{0.01563} & \textbf{0.04153} & 0.19138 & \textbf{1.00242} & 0.00612 \\

\midrule

128
& FNO & 0.00082 & 0.00403 & 0.03780 & 1.00500 & -- \\
& Singularity Space & 0.00060 & 0.00240 & 0.01940 & 1.00000 & 0.00023 \\
& + Loc. Refinement & \textbf{0.00030} & \textbf{0.00040} & \textbf{0.00140} & \textbf{0.99999} & 0.00006 \\
& + Scale Refinement & \textbf{0.00030} & \textbf{0.00040} & \textbf{0.00140} & \textbf{0.99999} & 0.00006 \\

\bottomrule
\end{tabular}
\end{table}

Table~\ref{tab:zeroshot_refinement} shows that at $M=8$, the refinement reduces the $L_2$ error from $0.08500$ to $0.04153$ and $L_\infty$ decreases from $0.36900$ to $0.19138$. This improvement is achieved mostly through the localization refinement, and only a small improvement is achieved by the scale refinement.
In the case of $M=128$, the metrics show greater improvement: $L_2$ decreases from $0.00240$ to $0.00040$, a $6\times$ reduction and $L_\infty$ decreases from $0.01940$ to $0.00140$, a $14\times$ reduction. The TV ratio stays close to one across all settings, indicating that the refinement preserves the prediction structure.

Tables~\ref{tab:m64_refinement} and~\ref{tab:zeroshot_refinement} both demonstrate substantial improvement in mean reconstruction performance, while our analysis in Section~\ref{sec:identifiability} indicates that these improvements are not guaranteed for every instance, especially under shocks with high sparsity and randomized centers, viscosities and amplitudes. Thus, we inspect the per-instance performance in the zero-shot setting for both $M=128$ and $M=8$. We found that under $M=128$, $98.5\%$ of samples improve ($197$ out of $200$ samples). Under the highly sparse $M=8$ setting, the refinement process improves $161$ samples ($80.5\%$), while for $39$ samples ($19.5\%$), the refinement resulted in increased reconstruction error. Looking closely into these $39$ samples showed that $34$ samples started with initial localization error below $10^{-3}$, applying the refinement process resulted in a relatively small over-correction, with a median error increase of $0.0012$. The remaining $5$ samples had larger initial errors, and the refinement process resulted in a median error increase of $0.075$. Despite showing improved mean reconstruction on the full test set, the zero-shot under highly sparse $M=8$ setting presents a limitation of the observation-guided refinement consistent with the identifiability-inspired analysis in Section~\ref{sec:identifiability}. 

\section{Conclusion and Future Directions}
In this work, we built upon the Singularity Space framework~\cite{baryosef2026singularityspace}. 
We showed how transformations applied directly to structured representations, guided by a partial observation, can improve per-instance predictions without retraining.
Through subspace and identifiability-inspired analyses, we discovered refinement directions and found how strongly observations can support the refinement process. Through these ideas we were able to reduce localization and scale errors, previously presented as limitations in~\cite{baryosef2026singularityspace}. 

Our experiments demonstrate a substantial improvement in pointwise reconstruction metrics under out-of-distribution observation degradations. At $M=64$ with $5\%$ noise, unseen during training, $L_2$ reconstruction error is reduced from $0.4066$ to $0.0452$ ($\approx 9\times$) post-refinement. Under $10\%$ unseen noise, $L_2$ reconstruction error decreases from $0.5823$ to $0.0668$ ($\approx 8.7\times$) post-refinement. At the zero-shot sparse observation, $M=8$, the $L_2$ reconstruction error decreases from $0.0850$ to $0.0415$ ($\approx 2\times$) post-refinement. These improvements were achieved without retraining or modifying the base generative model. However, they are limited by the degradation type and the amount of information left in the observation. We characterized these limitations through the practical identifiability-inspired analysis in Section~\ref{sec:identifiability}, which provides a way to evaluate the reliability of the refinement process.

Future work can extend the analysis to other signal families represented by different singularity structures. Furthermore, the identifiability analysis can be integrated into the adaptive refinement algorithm to act as a trigger-based mechanism for deciding whether refinement should be performed based on its reliability. 
An interesting direction to improve the reliability of the refinement algorithm is to develop theoretical stability bounds. Moreover, the ideas presented in this work could be extended to other transformations and applied to specific singularities that control structural or physical parameters of signals, such as smoothness or sharpness.

\section*{Acknowledgment} AA and EB were partially supported by the Israel Science Foundation (ISF 1873/21), Blavatnik Computer Science Research Fund, and the School of Mathematical Sciences, Tel Aviv University, Israel.

\bibliographystyle{plain}
\bibliography{references}

\end{document}